\documentclass{article}
\usepackage{iclr2026_conference,times}
\iclrfinalcopy

\usepackage{amsmath,amssymb,bm,booktabs,tabularx,array,graphicx,xcolor}
\usepackage{tikz}
\usetikzlibrary{positioning,arrows.meta,fit,calc,backgrounds}
\usepackage{microtype}
\usepackage[hidelinks]{hyperref}
\usepackage{url}
\definecolor{navy}{RGB}{32,63,92}

\newcommand{\method}{\textsc{Context-Fuse}}
\newcommand{\cls}{\mathcal{L}_{\mathrm{cls}}}
\newcommand{\rat}{\mathcal{L}_{\mathrm{rat}}}
\newcommand{\E}{\mathbb{E}}
\newcommand{\R}{\mathbb{R}}
\newcommand{\ind}{\mathbb{I}}
\newcommand{\norm}[1]{\left\lVert#1\right\rVert}

\newcommand{\concat}{\mathbin{\Vert}}
\title{Does Better Rationale Generation Improve Classification? Context-Aware Fusion and Dual-Head Reasoning Distillation for Small Language Models}
\author{\begin{minipage}[t]{\dimexpr\textwidth-2\tabcolsep\relax}
\centering\normalfont
\textbf{Guibin Chen}\\[0.65em]
Department of Electrical and Computer Engineering\\
New York University\\
\texttt{\href{mailto:gc3280@nyu.edu}{gc3280@nyu.edu}}
\end{minipage}}
\date{}
\hypersetup{pdftitle={Does Better Rationale Generation Improve Classification?},pdfauthor={Guibin Chen},pdfsubject={Context-aware fusion and dual-head reasoning distillation for small language models}}
\begin{document}
\maketitle
\lhead{Preprint}

\begin{abstract}
Small language models (SLMs) offer an attractive balance between semantic understanding and inference cost for large-scale classification. However, numerical evidence extracted from contextual data is awkward to represent as text, and better generative reasoning does not necessarily imply better discriminative decisions. We investigate these challenges in query--product relevance classification with a context-aware dual-head framework. A lightweight multilayer perceptron integrates numerical statistics of the candidate set with a final-layer language-model representation, avoiding textual serialization of numerical features. A discriminative head predicts relevance, while the original language-model head provides structured teacher-rationale supervision during training. We further examine rejection sampling and group relative policy optimization (GRPO) for factor-level rationale optimization. Preliminary results on a query-disjoint binary adaptation of the public ESCI dataset suggest that numerical fusion improves ROC-AUC from approximately 0.69 to 0.70, with a further gain of approximately 35 basis points from joint rationale supervision. Subsequent GRPO increases agreement with teacher factors by approximately 100 basis points, while classification ROC-AUC and macro-F1 exhibit no discernible improvement in the preliminary comparison. These observations motivate evaluating generative supervision in terms of downstream decision utility rather than rationale agreement alone. The framework retains direct discriminative inference without autoregressive rationale decoding.
\end{abstract}

\section{Introduction}
Decoder-only language models are increasingly adapted to discriminative tasks for which a single prediction, rather than an open-ended response, is required. In product search, for instance, a relevance system must decide whether a candidate satisfies a user's query while serving many candidate pairs under a constrained latency budget. A compact pretrained language model can capture semantic relationships that simple lexical matching misses, but a text-only pairwise classifier may ignore useful signals from the candidate set. Moreover, generating a chain of thought for every decision can introduce substantial decoding cost. These limitations motivate a model that can exploit richer evidence during training and make direct predictions at inference.

We focus on two forms of information that are not fully exploited by standard label-only supervised fine-tuning (SFT). First, a candidate is often easier to assess relative to the other products retrieved for the same query. A candidate with atypical lexical content may represent a different product category, whereas agreement with a dominant group of related titles may supply complementary evidence. Such statistics are naturally continuous and set-dependent. Appending all surrounding titles, or serializing precomputed numerical statistics in a text prompt, increases the token budget. Numerical tokenization and representation are themselves nontrivial modeling choices \citep{kreitner2026numeracy,gu2021toolkit,bonnier2024tabular}. We therefore study a late-fusion interface that directly combines a small numerical vector with a pooled language-model representation.

Second, a relevance label compresses several semantic judgments into one bit: what the user is searching for, whether the candidate serves the same purpose, whether its attributes satisfy constraints, and how mismatches affect the final decision. Teacher rationales can provide richer supervision than hard labels alone \citep{hsieh2023distilling}. Dual-head reasoning distillation (DHRD; \citealp{xu2025dual}) already demonstrates how a shared decoder can learn both a classifier and a train-time rationale generator without autoregressive decoding at deployment. We adopt this separation and specialize the rationale to a structured factor schema motivated by relevance reasoning work such as TaoSR1 \citep{dong2025taosr1}. The key question is not simply whether auxiliary reasoning helps initially, but whether further improvements to the rationale generator are transferred to the discriminative head.

This distinction is especially important in post-training. Rejection sampling and reinforcement learning can increase the likelihood of desirable outputs \citep{deepseek2025r1,shao2024deepseekmath}. However, when the reward is computed on generated rationale factors and the deployed classifier never consumes the generated sequence, the reasoning objective is only a proxy for decision quality. The shared backbone provides a route for transfer, but no architectural constraint guarantees that a reward-improving update will also improve a classifier's predictions. Teacher agreement is likewise not equivalent to correctness against independently annotated factors. Existing findings on explanation faithfulness \citep{turpin2023unfaithful} reinforce the need to evaluate reasoning and decisions separately, although our focus is transfer across two heads rather than the faithfulness of a generated explanation to an autoregressive answer.

We instantiate this investigation on a binary adaptation of the publicly available Shopping Queries Dataset (ESCI; \citealp{reddy2022shopping}), with query-disjoint training and testing. We compare label-only SFT, context fusion, auxiliary structured-rationale supervision, and rationale-focused post-training in a controlled framework. Our contributions are threefold:
\begin{itemize}
  \item \textbf{Context-aware numerical fusion.} We study a lightweight last-token fusion module for integrating query-conditioned candidate-set statistics into an SLM classifier without adding numerical feature tokens to its text prompt.
  \item \textbf{Train-time factor supervision.} We adapt DHRD to context-aware relevance classification, combining gold binary-label supervision with structured semantic-factor generation through a shared decoder, while retaining a single-pass discriminative inference path.
  \item \textbf{Reasoning-to-decision transfer analysis.} We examine whether rejection sampling and factor-reward GRPO improve the deployed classifier. Preliminary trends motivate a two-objective evaluation of factor agreement and downstream classification rather than treating rationale optimization as an automatic decision improvement.
\end{itemize}
The contribution lies in the integration and analysis of these components, rather than in the individual fusion, distillation, or reinforcement-learning algorithms. The empirical scope is the binary ESCI task.

\section{Related work}
\paragraph{Rationale distillation and efficient classification.}
\citet{hsieh2023distilling} use teacher rationales as an additional training task for smaller models, demonstrating that rationale supervision can improve data efficiency. DHRD \citep{xu2025dual} is the closest architectural predecessor: it attaches a classifier to a decoder-only model and uses an auxiliary reasoning loss during training, avoiding rationale generation at test time. We retain its essential separation of the classification and LM heads. Our extension is the integration of non-tokenized candidate-set features and the explicit evaluation of whether further rationale-focused post-training transfers to the already-trained classifier. Unlike a generative classifier that predicts a label after a chain of thought, the classifier here reads the prompt representation before any rationale tokens are generated.

\paragraph{Numerical and cross-modal fusion.}
Multimodal transformers routinely combine representations that originate outside the text-token stream. For example, LLaVA connects visual representations to a language model using a learned projection; subsequent work uses a lightweight MLP connector \citep{liu2023visual,liu2024improved}. The role of this analogy is architectural motivation, not an assertion that vision-token insertion is the same as our output-side fusion. Text-and-tabular classification is a particularly close precedent: \citet{gu2021toolkit} integrate categorical and numerical features with transformer text encoders, and \citet{bonnier2024tabular} investigate numerical encoding and attention-based fusion. Work on efficient number encodings \citep{kreitner2026numeracy} highlights tokenization costs. Our question is whether a compact output-side connector, operating on statistics of a query-specific product set rather than standalone tabular attributes, complements a low-latency dual-head classifier. A comparison with concatenation, serialized numeric inputs, and feature-only classifiers is necessary to isolate this contribution.

\paragraph{Relevance reasoning and reinforcement learning.}
The ESCI benchmark provides relevance labels for query--product pairs \citep{reddy2022shopping}. TaoSR1 \citep{dong2025taosr1} explores supervised reasoning, offline sampling with preference optimization, and difficulty-aware GRPO for e-commerce relevance. TaoSR-AGRL \citep{taosragrl2025} studies rule-aware rewards and guided replay for relevance reasoning. DeepSeek-R1 \citep{deepseek2025r1} combines rejection sampling, SFT and reinforcement learning; GRPO was introduced in DeepSeekMath \citep{shao2024deepseekmath}. We use these ideas for an auxiliary rationale policy rather than propose another GRPO estimator. The distinction is that the target of reward optimization and the deployed decision function are separate heads. We test their empirical coupling under controlled comparisons.

\paragraph{Multi-task optimization and proxy objectives.}
Shared-parameter multi-task learning can benefit from common representations but may also induce gradient interference. PCGrad \citep{yu2020gradient} offers one way to diagnose and mitigate conflicting task gradients. We use a local gradient argument to motivate a transfer analysis; it is not a novel optimization theorem. Work on unfaithful CoT explanations \citep{turpin2023unfaithful} addresses a related concern about interpreting verbalized reasoning as the mechanism of prediction. Here, we measure teacher-factor agreement and decision performance directly and do not interpret an improved agreement score as proof of faithful reasoning.

\section{Problem formulation}
Let $q$ be a user query and $t_i$ the title of candidate product $i$. For each query, let $\mathcal{C}_q=\{t_j\}_{j=1}^{n_q}$ denote the available candidate titles, including the target title. A sample is $(q,t_i,\mathcal{C}_q,y_i)$, where $y_i\in\{0,1\}$. We define an application-specific binary mapping of the four ESCI relevance labels:
\begin{equation}
y_i=\begin{cases}1 & \text{Exact (E) or Substitute (S)},\\0 & \text{Complement (C) or Irrelevant (I)}.\end{cases}
\label{eq:binary}
\end{equation}
Thus a complementary product is a negative example for this task even if it is useful to a shopper. This is not the original four-class ESCI leaderboard task. The aim is to estimate $p(y_i=1\mid q,t_i,\mathcal{C}_q)$, using only query and title text plus label-free candidate-set features at inference.

During training, a larger teacher provides a structured rationale $r_i=(r_{i,1},\ldots,r_{i,M_i})$ and categorical factor targets $a_i^*=(a_{i,1}^*,\ldots,a_{i,K}^*)$. A deterministic parser maps a generated rationale $r$ to factor values $a(r)$. The target label $y_i$ originates from ESCI annotations, whereas $a_i^*$ originates from the teacher and is not automatically a gold semantic annotation. The teacher has no role in the deployed classification path. Our evaluation therefore separates binary prediction quality from teacher-factor agreement.

\section{Method}
\label{sec:method}
\begin{figure}[t]
\centering
\resizebox{\linewidth}{!}{\begin{tikzpicture}[
  font=\sffamily\small,
  base/.style={draw=navy!85,rounded corners=3pt,align=center,minimum height=9mm,inner sep=4pt,fill=navy!5},
  train/.style={base,draw=orange!70!black,fill=orange!8},
  data/.style={base,draw=black!45,fill=black!3},
  flow/.style={-{Latex[length=2mm]},thick,draw=navy},
  aux/.style={-{Latex[length=2mm]},thick,dashed,draw=orange!75!black}]
\node[data,minimum width=34mm] (text) at (0,2.4) {Query + target title\\$x_i$};
\node[data,minimum width=33mm] (context) at (-4.0,2.4) {Same-query titles\\$\mathcal C_q$};
\node[base,minimum width=34mm] (back) at (0,0.95) {Shared decoder\\Transformer $f_\theta$};
\node[base,minimum width=33mm] (feat) at (-4.0,0.95) {TF--IDF statistics\\similarity / outliers};
\node[base,minimum width=34mm] (pool) at (0,-0.45) {Final-layer state\\last prompt token $h_i$};
\node[base,minimum width=33mm] (num) at (-4.0,-0.45) {Numerical MLP\\$u_i$};
\node[base,minimum width=34mm] (fuse) at (0,-1.7) {Late fusion MLP\\$\tilde h_i$};
\node[base,minimum width=34mm] (head) at (0,-2.95) {Classifier MLP\\accept / reject};
\node[base,minimum width=34mm] (decision) at (0,-4.15) {Probability $p_i$\\single-pass inference};
\node[train,minimum width=36mm] (lm) at (4.2,0.95) {Original LM head\\rationale policy $\pi$};
\node[train,minimum width=36mm] (rat) at (4.2,-0.45) {Sampled rationales +\\teacher factor targets};
\node[train,minimum width=36mm] (reward) at (4.2,-1.7) {Teacher agreement\\rejection sampling / GRPO};
\node[train,minimum width=36mm] (r_loss) at (4.2,-2.95) {Teacher-forced LM loss\\$\mathcal L_{\rm rat}$};
\node[train,minimum width=35mm] (c_loss) at (-4.0,-2.95) {Gold label + logits\\$\mathcal L_{\rm cls}$};
\node[train,minimum width=36mm] (joint) at (4.2,-4.15) {Joint SFT objective\\$\mathcal L_{\rm cls}+\lambda\mathcal L_{\rm rat}$};
\draw[flow] (text)--(back);\draw[flow](context)--(feat);\draw[flow](feat)--(num);\draw[flow](back)--(pool);\draw[flow](pool)--(fuse);\draw[flow](num.east)-| (fuse.west);\draw[flow](fuse)--(head);\draw[flow](head)--(decision);
\draw[aux](back)--(lm);\draw[aux](lm)--(rat);\draw[aux](rat)--(reward);\draw[aux](lm.east)--++(0.40,0)|-(r_loss.east);\draw[aux](head)--(c_loss);\draw[aux](r_loss)--(joint);\draw[aux](c_loss.south)--++(0,-1.9)-|(joint.south);
\end{tikzpicture}}
\caption{Overview of \method. A context encoder compresses same-query titles into numerical statistics. A lightweight MLP combines these statistics with the final-layer prompt representation for classification. The auxiliary LM head provides structured rationale supervision, and factor-based rewards support rationale-focused post-training. Dashed edges denote training-only paths.}
\label{fig:arch}
\end{figure}
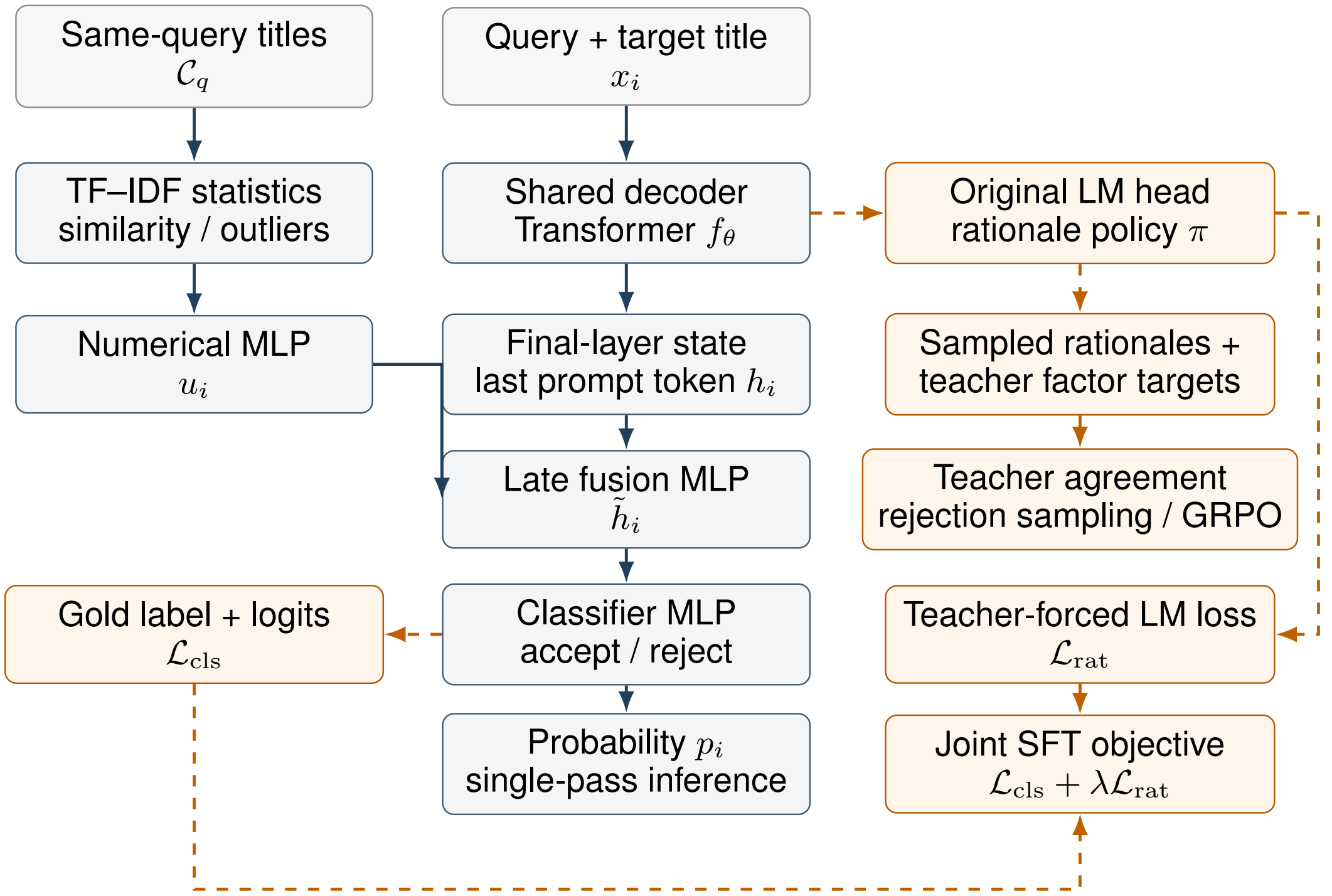

Figure~\ref{fig:arch} depicts the architecture studied in this work. The numerical branch maps a query-specific vector to the classifier representation, while the language-model head operates on the shared decoder's sequence states to generate structured factors. Only the classification path is required at inference. We formulate the model using classifier-side late fusion at the final prompt position.

\subsection{Query-conditioned numerical evidence}
\label{sec:features}
A pairwise model sees $(q,t_i)$ but not the distribution of candidate titles associated with $q$. We construct fixed-dimensional statistics that summarize this surrounding context. Let $v(s)$ denote an $\ell_2$-normalized TF--IDF representation of text $s$, with vocabulary and inverse-document-frequency weights estimated from a reference corpus. For a leakage-controlled protocol, the reference corpus must contain training text only. Then
\begin{equation}
s_q(i)=v(q)^\top v(t_i),\qquad s(i,j)=v(t_i)^\top v(t_j).
\end{equation}
Define $\mathcal{N}_i=\{j:j\ne i,\ t_j\in\mathcal{C}_q\}$. For $m_i=|\mathcal{N}_i|>0$, representative context statistics include
\begin{align}
\mu_i&=\frac{1}{m_i}\sum_{j\in\mathcal{N}_i}s(i,j),&
 s_i^{\max}&=\max_{j\in\mathcal{N}_i}s(i,j),\\
\sigma_i&=\sqrt{\frac{1}{m_i}\sum_{j\in\mathcal{N}_i}(s(i,j)-\mu_i)^2},&
 o_i&=1-\mu_i.\label{eq:features}
\end{align}
We can further compare the candidate's query similarity with the surrounding candidates' query similarities. Let $\bar s_{q,-i}$ and $\sigma_{q,-i}$ be their mean and standard deviation. A relative score is
\begin{equation}
 d_i=\frac{s_q(i)-\bar s_{q,-i}}{\sigma_{q,-i}+\epsilon},\qquad \epsilon>0.
\end{equation}
For example, a numerical vector may be formed as $z_i=[s_q(i),\mu_i,s_i^{\max},\sigma_i,o_i,d_i,\log(1+m_i),b_i]^\top$, where $b_i$ denotes context availability. If $m_i=0$, context statistics are set to predefined neutral values and the availability indicator is zero. This vector illustrates the feature families in the formulation. The simple outlier proxy $o_i$ is redundant with $\mu_i$; alternative outlier measures include robust rank, centroid distance, and local density. For a leakage-controlled implementation, standardization statistics are estimated from training samples alone, and all features exclude relevance labels and label frequencies.

The distinction between query and candidate-set evidence is substantive. Two candidates with similar lexical matches to a query can have different relations to the dominant product group. Conversely, a legitimate substitute can be a lexical outlier. Context statistics are therefore treated as soft evidence, not deterministic rules. We evaluate whether the classifier benefits from their use beyond the query and target title alone.

\subsection{Last-token numerical fusion}
For a decoder-only model $f_\theta$ with $L$ layers and hidden width $d$, let $x_i=\mathrm{Tok}(q,t_i)$ denote the input prompt and $H^{(L)}_i=f_\theta(x_i)\in\R^{T_i\times d}$ the output hidden-state sequence. We extract
\begin{equation}
h_i=H^{(L)}_{i,\ell_i,:},\qquad \ell_i=\text{last non-padding prompt position}.
\label{eq:pool}
\end{equation}
The term ``last token'' specifies the position within the last transformer layer; it does not mean the last token of the teacher rationale. A causal decoder ensures that the prompt state is independent of subsequent gold rationale tokens when teacher forcing is used. The same prompt boundary must be used in training and inference.

One lightweight realization of the fusion module is a residual MLP over the text state and normalized numerical vector $\tilde z_i\in\R^k$:
\begin{align}
 u_i &= \phi(W_z\tilde z_i+b_z),\\
 \tilde h_i &= h_i+W_2\phi\big(W_1[h_i\concat u_i]+b_1\big)+b_2,
 \label{eq:fusion}\\
 p_i &= \operatorname{softmax}\big(W_c\phi(W_h\tilde h_i+b_h)+b_c\big)_1,
 \label{eq:classifier}
\end{align}
where $u_i\in\R^{d_z}$, $W_1\in\R^{d_f\times(d+d_z)}$, $W_2\in\R^{d\times d_f}$, $W_z\in\R^{d_z\times k}$, and $\phi$ is a pointwise nonlinearity. The classifier's output layer has two logits. In this realization, the residual connection preserves a direct path for the text representation, and the numerical vector contributes only to the classification branch. The LM head does not directly consume $\tilde z_i$.

The fusion computation operates once per candidate, independent of text length, with approximately $O(kd_z+d_f(d+d_z)+dd_f)$ multiply-adds before the classifier. Relative to a prompt that serializes the same numerical vector as $K_z$ extra tokens, the text backbone processes $T_i$ rather than $T_i+K_z$ positions. The quadratic attention term changes from $O((T_i+K_z)^2d)$ to $O(T_i^2d)$ per layer, ignoring constants and implementation effects. This does not imply a measured wall-clock gain: contextual feature construction, batching, hardware, cache state and fusion overhead must be included in an end-to-end comparison. Relative to a label-only text classifier with no extra tokens, fusion adds rather than removes computation.

\subsection{Structured rationale generation and joint supervision}
\label{sec:dual}
We use the original LM head $g_\psi$ as a train-time rationale decoder. Given the input $x_i$, it autoregressively defines
\begin{equation}
 \pi_{\theta,\psi}(r_i\mid x_i)=\prod_{t=1}^{M_i}\pi_{\theta,\psi}(r_{i,t}\mid x_i,r_{i,<t}).
\end{equation}
The teacher rationale is serialized into a fixed schema rather than unconstrained prose. A structured schema can decompose the relevance judgment into four factors: query intent (the requested object or goal), core relation (whether the candidate serves that goal), soft attribute/constraint status, and decision rule (how the factors support the relevance judgment). Appendix~\ref{app:schema} illustrates a categorical realization of this decomposition. The schema is intentionally inspectable: factor values can be parsed and scored separately from free-text explanations.

For a gold label $y_i$, the discriminative objective is binary cross-entropy, equivalent to two-class softmax cross-entropy:
\begin{equation}
\cls=-\frac{1}{B}\sum_{i=1}^B\{y_i\log p_i+(1-y_i)\log(1-p_i)\}.
\label{eq:cls}
\end{equation}
With a rationale token mask $m_{i,t}$ that excludes padding and prompt tokens, we define
\begin{equation}
\rat=-\frac{1}{B}\sum_{i=1}^B\frac{\sum_{t=1}^{M_i}m_{i,t}\log\pi_{\theta,\psi}(r_{i,t}\mid x_i,r_{i,<t})}{\max(1,\sum_{t=1}^{M_i}m_{i,t})}.
\label{eq:rat}
\end{equation}
The per-example normalization in Eq.~\eqref{eq:rat} gives each rationale equal weight; a global token mean would instead weight examples by sequence length. The joint SFT objective is
\begin{equation}
\mathcal{L}_{\mathrm{SFT}}=\cls+\lambda\rat,\qquad\lambda\geq0.
\label{eq:joint}
\end{equation}
For a shared trainable backbone parameter vector $\theta$ (or its trainable adapter subset), $\nabla_\theta\mathcal L_{\mathrm{SFT}}=\nabla_\theta\cls+\lambda\nabla_\theta\rat$. With classifier-side fusion, the fusion and classifier parameters receive gradients only from $\cls$, while the LM head receives rationale gradients (subject to any embedding tying or frozen parameters). The two heads can consequently benefit from a shared representation without forcing the classifier to read the generated rationale.

A single teacher-forced pass through $[x_i;r_i]$ can provide both the prompt-boundary hidden state in Eq.~\eqref{eq:pool} and the rationale-token states. Using the state at the end of the entire teacher-forced sequence for classification would allow label-bearing rationale tokens to leak into the classifier and would create a training--inference mismatch. The prompt-boundary formulation avoids this source of leakage.

\subsection{Rationale-focused post-training}
\label{sec:post}
We study two mechanisms for improving the auxiliary policy after joint SFT. The objective of this stage is to improve factor agreement with teacher annotations, not to directly optimize classification. We distinguish offline selection of teacher-consistent rationales from online policy optimization, and formulate the corresponding objectives below.

\paragraph{Factor-based reward.}
Let $a_k(r)$ be the parsed value of factor $k$ in a sampled rationale and let $a_{i,k}^*$ be the reference teacher factor. For nonnegative weights $w_k$ and annotated factor set $\mathcal{K}_i$, define
\begin{equation}
 A_i(r)=\frac{\sum_{k\in\mathcal{K}_i}w_k\ind[a_k(r)=a_{i,k}^*]}{\sum_{k\in\mathcal{K}_i}w_k}.
\label{eq:reward}
\end{equation}
For a malformed output, the parser returns a special invalid symbol, scored as a mismatch rather than silently excluded. A sample with no annotated factors is excluded from this reward objective with the count reported. An optional format term yields $R_i(r)=A_i(r)-\gamma\ind[\text{invalid format}]$, with $\gamma\ge0$. Equal factor weights and $\gamma=0$ yield the unweighted mean factor agreement; nonuniform weights allow different factors to contribute unequally to the reward. This is a teacher-agreement reward, not a verifier of ground-truth reasoning correctness.

\paragraph{Rejection sampling.}
Given an SFT policy $\pi_0$, sample $N$ candidate rationales $r^{(1)},\ldots,r^{(N)}\sim\pi_0(\cdot\mid x_i)$. Retain candidates meeting a predefined format and reward threshold $\tau$, or retain the highest-reward candidate under a documented selection rule. Fine-tuning on the retained input--rationale pairs increases the likelihood of teacher-consistent outputs. Rejection sampling changes the composition of the supervised rationale set, whereas GRPO optimizes relative rewards across sampled generations. Their effects are therefore distinct; a standalone rejection-sampling result is not available in the present comparison.

\paragraph{Group relative policy optimization.}
Following \citet{shao2024deepseekmath,deepseek2025r1}, draw $G$ completions from the old policy for a given prompt. With rewards $R_j$, define the within-group normalized advantage
\begin{equation}
 \hat A_j=\frac{R_j-\bar R}{\sqrt{G^{-1}\sum_{l=1}^G(R_l-\bar R)^2}+\delta}.
\label{eq:adv}
\end{equation}
Groups with identical rewards have zero relative advantage. With token-level likelihood ratio $\rho_{j,t}=\pi_{\theta,\psi}(r_{j,t}\mid x,r_{j,<t})/\pi_{\rm old}(r_{j,t}\mid x,r_{j,<t})$, a standard clipped GRPO objective to maximize is
\begin{align}
\mathcal J_{\mathrm{GRPO}}=\E\bigg[\frac1G\sum_{j=1}^G\frac1{|r_j|}\sum_{t=1}^{|r_j|}\Big(&\min\{\rho_{j,t}\hat A_j,\operatorname{clip}(\rho_{j,t},1-\varepsilon,1+\varepsilon)\hat A_j\}\\[-2pt]
 &-\beta D_{j,t}\Big)\bigg],\label{eq:grpo}
\end{align}
where $D_{j,t}$ denotes the reference-policy KL penalty or its implementation-specific estimator, $\varepsilon$ is the clipping parameter, and $\beta$ controls regularization. The reference policy is held fixed in this formulation.

To isolate transfer through the shared decoder, rationale-only optimization can hold the fusion and classifier heads fixed while updating shared parameters from a common joint-SFT checkpoint. A frozen-backbone control distinguishes shared-representation transfer from head-specific learning: if the entire backbone and classifier are fixed, unchanged classification is structurally expected. A complementary joint-objective variant minimizes $-\mathcal J_{\rm GRPO}+\alpha\cls$. Distinguishing these protocols is essential for causal interpretation of the observed plateau.

\subsection{Why rationale improvement need not transfer}
\label{sec:transfer}
The dual-head architecture creates a shared representation but does not require the classifier to implement the same decision function as the rationale policy. Consider a local parameter update $\theta'=\theta-\eta g_r$, where $g_r$ is a gradient of a rationale loss (or the negative reward-objective gradient), $g_c=\nabla_\theta\cls$, and $\eta>0$. Assuming differentiability and a locally bounded Hessian, a first-order Taylor expansion gives
\begin{equation}
 \cls(\theta')-\cls(\theta)=-\eta g_c^\top g_r+O(\eta^2\norm{g_r}^2).
\label{eq:transfer}
\end{equation}
If the shared gradients align, a small rationale update can improve classification loss; near-orthogonal gradients predict little first-order transfer, and a negative inner product can degrade it. Even a positive inner product on a training batch does not guarantee increased held-out ROC-AUC or macro-F1. A classifier may also have already learned the decision-relevant factors, while later improvements to formatting or redundant factors raise teacher agreement without changing label scores. These are hypotheses, not conclusions established by the reported aggregate metrics. We propose measuring gradient alignment, factor-specific changes and classifier prediction flips to distinguish them (Section~\ref{sec:diagnostics}).

\section{Experimental setup}
\label{sec:exp}
\subsection{Dataset and evaluation setting}
We study the public Shopping Queries Dataset (ESCI), which provides Exact, Substitute, Complement and Irrelevant relevance judgments for query--product pairs \citep{reddy2022shopping}. The binary adaptation contains 30,000 training pairs and 10,000 test pairs, with disjoint training and test queries. We use the label mapping in Eq.~\eqref{eq:binary}. The classification input consists of the query and target product title; numerical context features summarize other product titles associated with the same query.

\begin{table}[t]
\centering\small
\caption{Dataset setup for the binary relevance task.}
\label{tab:data}
\begin{tabular}{lr}
\toprule
Quantity & Specification\\\midrule
Training pairs & 30,000\\
Test pairs & 10,000\\
Train--test query overlap & None\\
Positive class & Exact / Substitute\\
Negative class & Complement / Irrelevant\\\bottomrule
\end{tabular}
\end{table}

The context-aware setting differs from strict pairwise inference because other titles associated with the same query are available at prediction time. Candidate-set construction must be label-independent. A leakage-controlled evaluation further requires training-only fitting of feature transformations, query-disjoint validation for model selection, and no use of test labels for feature extraction or reward design.

\subsection{Model variants}
The framework uses a small decoder-only language model from the Qwen family. We distinguish the following stages: label-only SFT, supervised classification with numerical fusion, joint classification and structured-rationale SFT, and rationale-focused post-training. The latter includes rejection sampling and GRPO as separate optimization mechanisms. The preliminary comparison in Section~\ref{sec:results} summarizes the available trends; it does not isolate all architectural and optimization effects. A matched-head text-only classifier, text serialization of the same numerical vector, text-only DHRD, and matched-budget supervised continuation provide relevant controls for identifying those effects.

\subsection{Metrics and statistical protocol}
Classification metrics are ROC-AUC computed from continuous accept probabilities, macro-F1 computed from per-class F1 at a validation-selected fixed threshold, and accept/reject recall. In particular, $\mathrm{MacroF1}=(F1_0+F1_1)/2$. One basis point (bp) is $10^{-4}$ in metrics on the unit scale; 100 bps correspond to one percentage point. For rationale evaluation, let $\mathcal I_k$ denote test examples with a reference value for factor $k$. We report
\begin{equation}
 \mathrm{Agree}_k=\frac{1}{|\mathcal I_k|}\sum_{i\in\mathcal I_k}\ind[a_k(\hat r_i)=a_{i,k}^*],\qquad
 \mathrm{Agree}_{\rm macro}=\frac{1}{K}\sum_{k=1}^K\mathrm{Agree}_k,
\end{equation}
where malformed generations count as mismatches and absent references are reported. Complementary metrics include joint exact match across all factors, valid-format rate, and agreement against independent human annotations. Teacher agreement should not be labeled ``factor accuracy'' without a validated reference.

For uncertainty estimation, paired bootstrap resampling by \emph{query group} preserves within-query dependence. Repeated training runs are needed to quantify seed variability separately. A practically meaningful equivalence margin is required to establish negligible transfer; a confidence interval spanning zero is not evidence of equivalence. We distinguish the architectural token-saving property from measured end-to-end latency, which additionally depends on feature construction, batching, hardware, precision, and caching.

\section{Results and analysis}
\label{sec:results}
Table~\ref{tab:main} summarizes the approximate preliminary performance trends. Absolute macro-F1 and factor-agreement scores are not reported where only their changes are available. The results are descriptive; repeated-run uncertainty estimates and measured inference latency are not available in this comparison.

\begin{table}[t]
\centering\small
\caption{Preliminary classification and factor-agreement results on the query-disjoint binary ESCI task. Changes are in basis points (bp) relative to the corresponding preceding stage. A dash denotes an unreported or inapplicable quantity. Values are approximate; the joint-SFT AUC is inferred from the stated gain over fusion. The GRPO comparison is against the pre-GRPO model.}
\label{tab:main}
\setlength{\tabcolsep}{4pt}
\begin{tabularx}{\linewidth}{>{\raggedright\arraybackslash}Xrrrr}
\toprule
Method & ROC-AUC & $\Delta$AUC & $\Delta$F1 & $\Delta$Agree.\\\midrule
Label-only SFT & 0.69 & -- & -- & --\\
+ Numerical fusion & 0.70 & +100 & +40 & --\\
+ Joint rationale SFT & $\sim$0.7035 & +35 & -- & --\\
+ GRPO & -- & $\sim$0 & $\sim$0 & +100\\\bottomrule
\end{tabularx}
\end{table}

\subsection{RQ1: Does numerical context improve classification?}
The reported label-only ROC-AUC is approximately 0.69, increasing to 0.70 with numerical fusion (a 100-bp absolute difference). The reported macro-F1 gain is approximately 40 bps. Conditional on a matched text-only classification head and a label-free context pipeline, this pattern is consistent with contextual statistics adding useful evidence not fully captured by query--title text. It does not by itself establish that language models cannot process numerical text, that fusion is preferable to token serialization, or that any particular outlier feature is necessary. The serialization control and feature-family ablations will distinguish representational benefits from access to extra information. A query-size stratification will test whether context contributes most when the candidate set is sufficiently large. Performance should also be broken down by original ESCI labels, particularly Substitute versus Complement, where semantic distinctions matter.

\subsection{RQ2: Does structured auxiliary supervision improve the classifier?}
Joint supervision yields a preliminary AUC improvement of approximately 35 bps beyond numerical fusion. This pattern is consistent with structured rationales providing useful semantic supervision to the shared backbone, although repeated-seed evaluation and matched-budget label-only training are needed to isolate the effect. A four-cell factorial comparison (text only vs. fusion; label only vs. joint rationale loss) is especially important: it can show whether context and rationale supervision have additive or interacting effects. Without text-only DHRD we cannot attribute the interaction uniquely to our integration. Comparing free-form rationales, structured rationales and direct factor classification can further separate semantic supervision from sequence-generation effects.

\subsection{RQ3: Do further rationale improvements transfer?}
Following GRPO, preliminary test-set factor agreement with teacher references increases by approximately 100 bps, while classifier ROC-AUC and macro-F1 remain approximately unchanged. This descriptive contrast suggests that improvement of the rationale-generation proxy need not be accompanied by a corresponding gain in the deployed classifier. Establishing this interpretation requires shared-backbone updates, matched-compute controls, and uncertainty estimates. It does not show that GRPO is generally ineffective, that rationales are useless, or that every factor improves. Indeed, the preceding joint-SFT result is compatible with a benefit from auxiliary rationale training. The distinction is between the initial addition of semantic supervision and subsequent optimization of an already trained rationale policy.

\section{Diagnosing reasoning-to-decision transfer}
The observed plateau motivates four complementary diagnostics: shared-parameter gradient alignment, paired classifier corrections and regressions, factor-specific reward ablations, and matched-compute controls. Appendix~\ref{sec:diagnostics} develops these prospective analyses. The present aggregate results do not establish a causal mechanism, and shared-parameter updates must be distinguished from LM-head-only optimization.

\section{Limitations and discussion}
This study considers one application-specific binary transformation of ESCI and a single family of small decoder models. The reported trends may depend on the sample distribution, candidate-set construction, teacher quality, reward definition, model scale and optimization budget. A result on this binary task cannot establish performance on the original ESCI ranking or four-way classification benchmarks, nor does it establish a general failure of reasoning distillation. Additional datasets (e.g., entailment or retrieval relevance with genuinely available context), additional students and multiple seeds are required for broader claims.

The numerical feature branch assumes access to a candidate set at inference time. Its benefits may diminish for single-pair requests, under distribution shift or when a retrieved set is dominated by irrelevant items. Context features must be computed without labels, and no training or test query overlap is sufficient by itself to rule out all product duplication or other leakage. Any use of teacher-provided references must distinguish semantic correctness from agreement, and the rationale head's outputs are not an explanation of the classifier's actual decision unless separately validated. The current study does not claim that more factor agreement causes less or no classification improvement in general.

The architecture incorporates established techniques from text--tabular fusion, DHRD and reasoning post-training. The current evidence is preliminary and does not isolate the contributions of additional context, fusion design and optimization budget. In particular, the absence of an observed classification gain is not a statistical demonstration of equivalence. Measured efficiency and stronger controlled comparisons are needed to support broader conclusions.

\section{Conclusion}
We investigate a context-aware dual-head framework for combining compact numerical evidence with structured rationale supervision in small language-model classifiers. Numerical statistics derived from same-query candidate titles are integrated with a pooled text representation, while a separate LM head provides auxiliary reasoning supervision without requiring rationale decoding during classification. Preliminary results on a binary ESCI adaptation suggest that numerical fusion and joint rationale supervision improve ROC-AUC, whereas further improvement in teacher-factor agreement after GRPO is not accompanied by an observable classification gain. These findings motivate a distinction between generative agreement and downstream decision utility. Future work will examine the conditions under which rationale-focused updates transfer across shared representations and evaluate the robustness of this observation across models and tasks.

\paragraph{Data availability.} The Shopping Queries Dataset is publicly available at \url{https://github.com/amazon-science/esci-data}.

\bibliographystyle{iclr2026_conference}
\bibliography{references}

\clearpage
\appendix
\section{Example structured factor representation}
\label{app:schema}
The following example illustrates how relevance judgments can be decomposed into parseable categorical factors. Optional free-text spans can provide explanations, while agreement and reward are evaluated on categorical values. The example is illustrative rather than a reproduction of a dataset annotation.
\begin{table}[htbp]
\small\centering
\caption{Example categorical factor vocabulary for relevance reasoning.}
\begin{tabularx}{\linewidth}{>{\raggedright\arraybackslash}p{.26\linewidth} >{\raggedright\arraybackslash}X}
\toprule
Field & Example categorical values / purpose\\\midrule
\texttt{query\_intent} & \texttt{item}, \texttt{accessory}, \texttt{service}, \texttt{ambiguous}: requested object type.\\
\texttt{core\_relation} & \texttt{exact}, \texttt{substitute}, \texttt{complement}, \texttt{unrelated}, \texttt{unknown}: relation to the requested object.\\
\texttt{constraint\_}\allowbreak\texttt{status} & \texttt{satisfied}, \texttt{soft\_mismatch}, \texttt{hard\_mismatch}, \texttt{unknown}, \texttt{not\_specified}: attribute/constraint satisfaction.\\
\texttt{decision\_rule} & \texttt{same\_purpose}, \texttt{acceptable\_}\allowbreak\texttt{alternative}, \texttt{different\_}\allowbreak\texttt{purpose}, \texttt{constraint\_}\allowbreak\texttt{conflict}, \texttt{uncertain}: semantic basis of the decision.\\\bottomrule
\end{tabularx}
\end{table}
Consider the synthetic example of the query ``ceramic coffee mug'' and the title ``silicone lid for ceramic coffee mugs.'' A possible structured representation is:
\begin{verbatim}
{"query_intent":"item",
 "core_relation":"complement",
 "constraint_status":"unknown",
 "decision_rule":"different_purpose"}
\end{verbatim}
A teacher prompt should instruct the model to use the available query and title, avoid inventing missing product attributes, return a fixed vocabulary and distinguish uncertainty from contradiction. Teacher conditioning on the original label or surrounding context affects the interpretation of the rationale. A label-conditioned teacher may provide more coherent explanations but risks generating post-hoc or tautological labels; it must not create a classifier input leak. The held-out factor references are created independently of student generations, and no test factor is used for training, rejection sampling, reward fitting or threshold tuning.

\section{Diagnosing reasoning-to-decision transfer}
\label{sec:diagnostics}
We outline prospective diagnostic analyses to distinguish possible explanations for the observed plateau.

\paragraph{Gradient alignment.} For matched held-out validation batches, compute the cosine similarity between classification and rationale gradients on the shared trainable parameters:
\begin{equation}
 \operatorname{Align}(g_c,g_r)=\frac{g_c^\top g_r}{\norm{g_c}\norm{g_r}+\epsilon}.
\end{equation}
Record its distribution and layer/adapter-level breakdown before and after post-training. Also track gradient norms, the share of zero-advantage rollout groups and reward saturation. Negative or near-zero alignment would be consistent with the local argument in Eq.~\eqref{eq:transfer}, but would not alone establish causality. If only the LM head or non-shared parameters receive updates, the transfer hypothesis is not being tested.

\paragraph{Paired prediction analysis.} Let $\hat y_i^0$ and $\hat y_i^1$ be classifier predictions before and after rationale-focused training, with the same validation-selected threshold. Define correction and regression rates:\begin{align*} C&=N^{-1}\sum_i\ind[\hat y_i^0\ne y_i,\hat y_i^1=y_i],\\ D&=N^{-1}\sum_i\ind[\hat y_i^0=y_i,\hat y_i^1\ne y_i].\end{align*} The net accuracy change is $C-D$. A flat aggregate score can conceal offsetting corrections and regressions. Measure both rates, the change in probability margin, AUC rank changes, and the same statistics conditional on whether factor agreement improved. Such conditional associations are diagnostic, not causal effects of a factor.

\paragraph{Factor relevance and reward ablations.} Different factor values may have different decision utility. Compare equal weighting, core-relation-only rewards, attribute/constraint rewards, and a variant that explicitly combines the classification objective with the rationale objective. Estimate factor importance on training/validation only; do not tune on the final test set. Evaluate whether the teacher factors agree with the original labels and a manually annotated subset. A rise in agreement on already-easy or weakly relevant factors may explain limited transfer more plausibly than a uniform gain in decision-critical factors. Such analysis could motivate a decision-aware reward that emphasizes factors with measurable classification utility.

\paragraph{Matched budget and inference efficiency.} Compare rationale-only GRPO with extra label-only and joint-SFT updates, matching data exposure and reporting total optimization and rollout compute. A frozen-backbone control isolates head-specific gains; a shared-backbone control tests actual transfer. Report a paired query-bootstrap confidence interval and, where justified, an equivalence test. For the efficiency claim compare text serialization, context-title prompts, last-token fusion and generative rationale decoding at a fixed batch size with identical backbone and hardware. These comparisons distinguish an architectural reduction in prompt tokens from a measured end-to-end latency reduction.

\end{document}